\documentclass{article}

\usepackage[final]{neurips_2024}

\usepackage[utf8]{inputenc} % allow utf-8 input
\usepackage[T1]{fontenc}    % use 8-bit T1 fonts
\usepackage{hyperref}       % hyperlinks
\usepackage{url}            % simple URL typesetting
\usepackage{booktabs}       % professional-quality tables
\usepackage{amsfonts}       % blackboard math symbols
\usepackage{nicefrac}       % compact symbols for 1/2, etc.
\usepackage{microtype}      % microtypography
\usepackage{xcolor}         % colors

\usepackage{graphicx}
\usepackage{amsmath}
\usepackage{amssymb}
\usepackage{pifont}
\usepackage{multirow}
\usepackage{subcaption}
\usepackage{algorithm}
\usepackage{algpseudocode}
\usepackage{bbm}
\usepackage{makecell}
\usepackage{booktabs}
\usepackage{graphicx}
\usepackage{colortbl}

\definecolor{lightyellow}{HTML}{FFFFE6}

\newcommand{\cmark}{\ding{51}}
\newcommand{\xmark}{\ding{55}}

\title{Text-Infused Attention and Foreground-Aware Modeling for Zero-Shot Temporal Action Detection}

\author{
Yearang Lee \quad Ho-Joong Kim \quad Seong-Whan Lee\thanks{Corresponding author}  \\[2.5pt]
 \normalsize Dept. of Artificial Intelligence, Korea University, Seoul, Korea\\[0.75pt]
 {\tt\small \{yr\_lee, hojoong\_kim, sw.lee\}@korea.ac.kr} \vspace{-8pt}\\
}

\begin{document}

\maketitle

%%%%%%%%%%%%%%%%%%%%%%%
%    Abstract    %
%%%%%%%%%%%%%%%%%%%%%%%
\begin{abstract}
    Zero-Shot Temporal Action Detection (ZSTAD) aims to classify and localize action segments in untrimmed videos for unseen action categories.
    Most existing ZSTAD methods utilize a foreground-based approach, limiting the integration of text and visual features due to their reliance on pre-extracted proposals.
    In this paper, we introduce a cross-modal ZSTAD baseline with mutual cross-attention, integrating both text and visual information throughout the detection process.
    Our simple approach results in superior performance compared to previous methods.
    Despite this improvement, we further identify a common-action bias issue that the cross-modal baseline over-focus on common sub-actions due to a lack of ability to discriminate text-related visual parts.
    To address this issue, we propose Text-infused attention and Foreground-aware Action Detection (Ti-FAD), which enhances the ability to focus on text-related sub-actions and distinguish relevant action segments from the background.
    Our extensive experiments demonstrate that Ti-FAD outperforms the state-of-the-art methods on ZSTAD benchmarks by a large margin:  41.2\% (+ 11.0\%) on THUMOS14 and 32.0\% (+ 5.4\%) on ActivityNet~v1.3.
    Code is available at: \href{https://github.com/YearangLee/Ti-FAD}{https://github.com/YearangLee/Ti-FAD}.
    % \href{https://github.com/YR-L/Ti-FAD}{https://github.com/YR-L/Ti-FAD}.
    % yearang-lee, yr-leee, Yearang-Lee, YearangLee
    % whyrlee
    % Employing a vision-language pre-training strategy, ZSTAD learns generalizable semantic representations from text-video pairs.
    % However, existing methods suffer from a lack of

    % fine-grained semantic information for novel categories due to a misalignment between texts and their corresponding discriminative visual cues.
    % To address this issue, we propose a novel Text-infused attention and Foreground-Aware Action Detection (Ti-FAD) model, which guides the model to capture fine-grained cross-modal information.
    % We incorporate a Gaussian salient attentive mask that guides discriminative visual cues toward correct alignment with their corresponding textual representations. 
    % Furthermore, we introduce a foreground-aware head which emphasizes the action regions while suppressing irrelevant background frames.
    % Our extensive experiments demonstrate that Ti-FAD outperforms the state-of-the-art methods on the popular ZSTAD benchmarks by a large margin:  35.9\% (+ 11.1\%) on THUMOS14, and 29.7\% (+ 7.7\%) on ActivityNet v1.3 in terms of mAP for unseen classes.
\end{abstract}

%%%%%%%%%%%%%%%%%%%%%%%
%    Introduction    %
%%%%%%%%%%%%%%%%%%%%%%%
\section{Introduction}
\label{sec:intro}
    Temporal action detection (TAD) is a fundamental task in video understanding, aiming to localize and classify action instances within untrimmed videos. 
    Conventional TAD methods are time-consuming and expensive for annotating long untrimmed videos, making them impractical for real-world scenarios. 
    Zero-shot temporal action detection (ZSTAD) \cite{2EffPrompt,3STALE,6ZEETAD,7Unloc,1ZSTAD} has been introduced to recognize unseen action categories that are not included in the training dataset by utilizing arbitrary categories defined by textual descriptions.
    As large-scale pre-trained visual-language (ViL) models (e.g. CLIP \cite{CLIP} and ALIGN \cite{align}) have shown impressive performance on zero-shot downstream tasks, recent works \cite{3STALE,6ZEETAD,7Unloc} have extended their application to ZSTAD.
    
\begin{figure}[!t]
        \centering
        \includegraphics[width=0.95\linewidth]{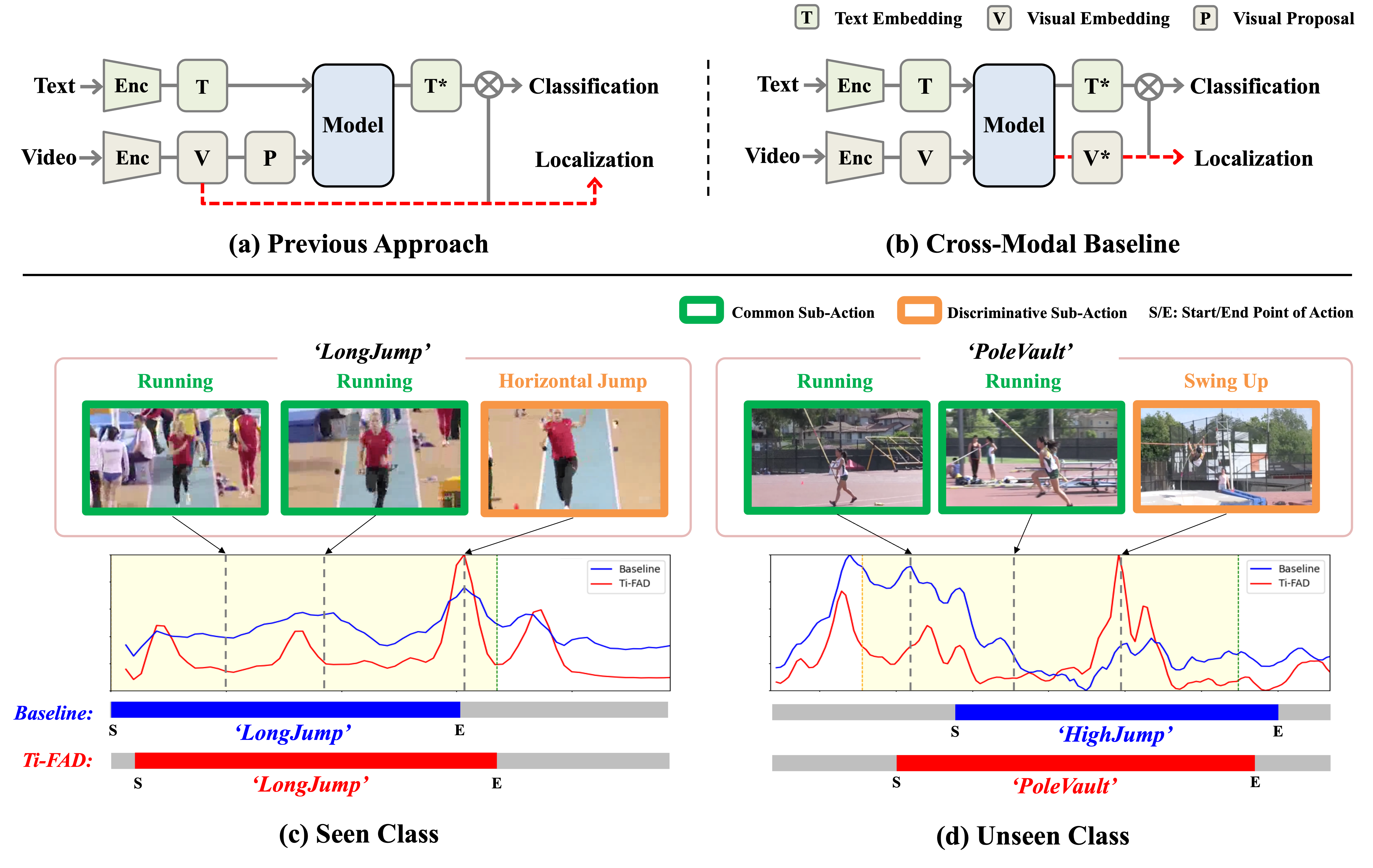}
        \vspace{-5pt}
        \caption{Top: the structure comparison of (a) the previous foreground-based approach and (b) our cross-modal baseline. Bottom: the example of the common-action bias issue.
        %\textbf{(c)} seen class \textit{LongJump} and \textbf{(d)} unseen class \textit{PoleVault}.
        The \colorbox{lightyellow}{yellow section} represents ground-truth segments. The \textcolor{blue}{blue} and \textcolor{red}{red} lines denote the classification scores for our cross-modal baseline and Ti-FAD, respectively.} 
        \label{fig:motivation}
        \vspace{-15pt}
    \end{figure}

    Most existing ZSTAD methods \cite{2EffPrompt,3STALE,6ZEETAD} employ a foreground-based approach that initially generates the foreground candidate proposals from the visual features and subsequently fuses them with the text features, as shown in Fig.~\ref{fig:motivation}~(a).
    This foreground-based approach fuses only text features with visual features in the foreground, following a previous ViL model trained on an environment containing the foreground.
    % This foreground-based approach focuses on fusing text features only with foreground-contained features because the previous ViL models were trained in foreground-contained environments.
    However, addressing only foreground features limits the use of the entire information of text-visual modalities due to the following two reasons: 
    (1) the text features are only incorporated with the foreground candidate proposals that contain the partial information of the video, and 
    (2) the visual features are utilized for localization without incorporating the text features.
    % While the foreground-based approach achieves reasonable results, these methods only update the partial information of both modalities, thereby limiting the ability to exploit both video and text representation.

    %  shows the framework of the foreground-based approach, which limits the detection process to utilize the entire information of text-visual modalities due to the following two reasons: 
    % (1) the text features are only incorporated with the foreground candidate proposals that contain the partial information of the video; and 
    % (2) the visual features are used without incorporating updates from the text features for the classification and localization step.
    % the visual features, without being updated by the text features, are used in the classification and localization stages.
    % only the visual features are fed into the localization branch, resulting in a lack of text guidance for localization in unseen scenarios.

    To demonstrate the importance of incorporating both text and video information throughout the entire detection process, we construct a simple cross-modal baseline employing the attention mechanism \cite{Transformer}, as illustrated in Fig.~\ref{fig:motivation}~(b).
    % This model integrates both types of information without relying on pre-extracted proposals.
    % To leverage both text and video information in the entire detection process, we construct a simple cross-modal baseline model, as illustrated in Fig.~\ref{fig:motivation}~(b).
    % This model integrates both types of information without pre-extracted proposals.
    % In the fusion step, our cross-modal baseline simultaneously updates text and video features by utilizing mutual cross-attention, enabling the model to learn from modal information of each other.
    Even with this simple approach, we confirm that our cross-modal baseline achieves superior performance compared to the previous methods \cite{2EffPrompt,3STALE,6ZEETAD} (Sec.~\ref{sec:baseline}).
    However, we observe an \textit{common-action bias issue} in our cross-modal baseline that the classification score tends to capture the common sub-actions within the ground truth.

    To illustrate this issue, we investigate classification scores of seen and unseen classes.
    Fig.~\ref{fig:motivation}~((c)-(d)) shows an example of the \textit{common-action bias issue} by comparing the classification scores that represent the similarity of text and video features. 
    As shown in Fig.~\ref{fig:motivation}~(c), our cross-modal baseline (\textcolor{blue}{blue line}) achieves focusing on the text-related parts but fails to clearly differentiate between two sub-actions \textit{Running} and \textit{Horizontal Jump}, resulting in the model focusing on common sub-actions regardless of the specific text input.
    % obtains the classification scores for \textit{Running} and \textit{Horizontal Jump} with a minimal difference, and thus predicts a seen class \textit{'LongJump'} based on both \textit{Running} and e.g., \textit{Horizontal Jump} sub-actions within the ground-truth.
    As shown in Fig.~\ref{fig:motivation}~(d), for the unseen class, our baseline (\textcolor{blue}{blue line}) over-focuses on the common sub-actions (e.g., \textit{Running}) that are common visual information contained in the seen ground-truth set.
    Consequently, our cross-modal baseline incorrectly detects the \textit{PoleVault} action as \textit{HighJump}.
    \textit{How can we enable the model to focus on the text-related discriminative sub-action (e.g., \textit{Swing Up}) to alleviate the common-action bias issue?}

    In this paper, we propose a novel Text-infused attention and Foreground-aware Action Detection (Ti-FAD) method, which captures discriminative sub-actions for accurate detection of action instances.
    Built upon our cross-modal baseline model, Ti-FAD introduces two key modules to solve the \textit{common action bias issue}: 
    (1) Text-infused Cross Attention (TiCA) that enables the model to focus on the discriminative sub-actions that are most relevant to the text description,
    and (2) a foreground-aware head that accurately distinguishes action segments from the background.
    These enhancements enable Ti-FAD to improve the integration of text and visual information, leading to more precise classification and localization of action instances in untrimmed videos.
    % Built upon our cross-modal baseline model, we further improves the  by proposing two modules: 1) a salient attentive mask (SAM) that guides the model to focus on discriminative sub-action features, and 2) a foreground-aware head to distinguish action from the background.
    % Our SAM dynamically focus on the sailent visual features utilizing a Gaussian kernel during fusion of visual and text features.
    % In addition, our foreground-aware head contributes to Ti-FAD concentrating on the class-agnostic foreground visual features in untrimmed videos that contain action-irrelevant background features.
    As shown in Fig.~\ref{fig:motivation}~((c)-(d)), our Ti-FAD (\textcolor{red}{red line}) captures the discriminative sub-action parts in the video.
    % captures the discriminative sub-action (e.g. \textit{Horizontal Jump}) for the seen action \textit{LongJump}.
    % This leads to correct detection result for the unseen class \textit{PoleVault} [due to][via] Ti-FAD (\textcolor{red}{red line}) captureing the discriminative sub-action (e.g. \textit{Swing Up}), as shown in Fig.~\ref{fig:motivation}~(d).
    % To verify the effectiveness of our Ti-FAD, we perform experiments on the two ZSTAD benchmarks, such as THUMOS14 and ActivityNet~v1.3.
    % The experiments show that our cross-modal baseline demonstrates comparable performance to existing methods [without text prompt tuning], and our Ti-FAD outperforms previous state-of-the-art methods.

    In summary, our main contributions are as follows: 
    \begin{itemize}
        \vspace{-5pt}
        \item We construct a novel cross-modal baseline that integrates text and visual features throughout the entire temporal action detection process.
        \item We propose Ti-FAD, which incorporates TiCA and a foreground-aware head to focus on discriminative sub-actions, particularly in unseen action categories.
        \item Our extensive experiments on THUMOS14 and ActivityNet~v1.3 demonstrate that our Ti-FAD outperforms state-of-the-art methods by a considerable margin.
        \vspace{-5pt}
    \end{itemize}

    \begin{figure}[!t]
        \centering
        \begin{tabular}{ccc}
            \includegraphics[width=0.28\linewidth]{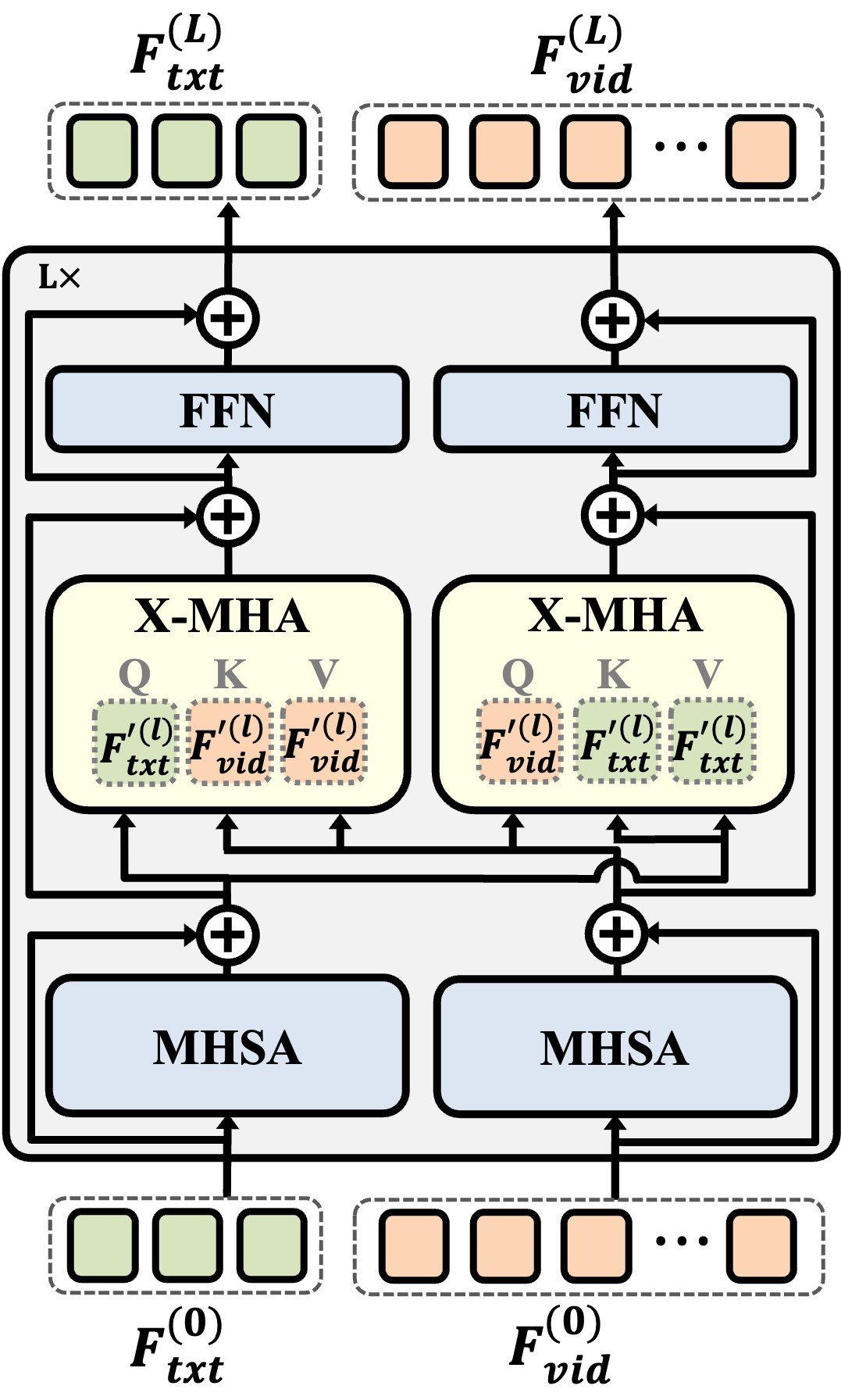} & & 
            \includegraphics[width=0.65\linewidth]{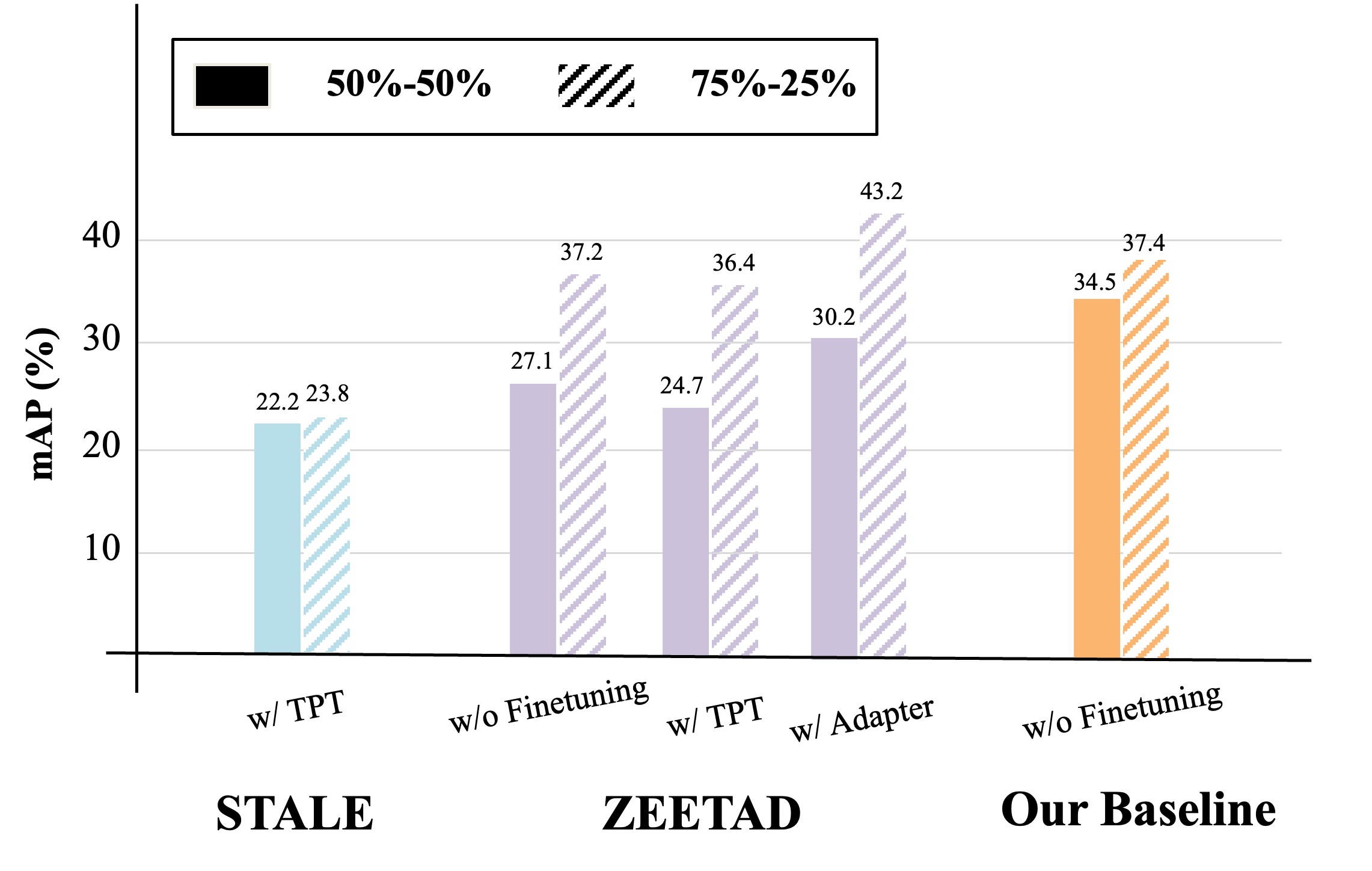} \\
            \small (a) & & \small (b)\\
        \end{tabular}

        \vspace{-1pt}
        \caption{
        (a) Structure of our cross-modal baseline. 
        (b) Comparison with existing methods under 50\%-50\% and 75\%-25\% settings on THUMOS14.
        TPT denotes text prompt tuning.}
        \label{fig:baseline}
        \vspace{-10pt}
    \end{figure}

%%%%%%%%%%%%%%%%%%%%%%%
%    Related Work    %
%%%%%%%%%%%%%%%%%%%%%%%
\section{Related Work}
\label{sec:relatedwork}
    % \paragraph{Vision-Language Models.}
    \noindent \textbf{Vision-Language Models.}
    % Vision-language models aim to infer by aligning the representations of image-text pairs. 
    CLIP \cite{CLIP} and ALIGN \cite{align} perform cross-modal contrastive learning on image-text pairs, exhibiting robust performance in open-set image classification tasks.
    Previous works \cite{2EffPrompt,3STALE,6ZEETAD} have explored adaptation methods such as text prompt tuning \cite{TPT} to apply these models for downstream tasks.
    In this work, we utilize the CLIP text encoder to extract text features directly, without employing any text prompt tuning.

    % \paragraph{Temporal Action Detection.} 
    \noindent \textbf{Temporal Action Detection.} 
    Existing TAD methods \cite{8dcan,AFSD,BMN,BSN,pointtad,TE-TAD,Tridet,ActionFormer} have explored various approaches for localizing and classifying actions in untrimmed videos.
    Among these methods, anchor-free detectors \cite{AFSD,Tridet,ActionFormer} have demonstrated superior performance by capturing long-length actions and simplifying the detection process.
    In this work, we adopt ActionFormer \cite{ActionFormer} as our baseline detector because of its superior performance and wide applicability across various datasets.
    
    % \paragraph{Zero-Shot Temporal Action Detection.} 
    \noindent \textbf{Zero-Shot Temporal Action Detection.} 
    ZSTAD extends TAD to open-set scenarios.
    To employ ViL models for ZSTAD, the previous methods \cite{2EffPrompt,3STALE,5TranZAD,6ZEETAD,4TN-ZSTAD} follow a foreground-based approach and adopt the text prompt tuning strategies.
    EffPrompt \cite{2EffPrompt} generates action foreground proposals via an off-the-shelf proposal detector (e.g., BMN \cite{BMN}) and classifies actions utilizing CLIP \cite{CLIP}.
    STALE \cite{3STALE} and ZEETAD \cite{6ZEETAD} generate the foreground candidate proposals utilizing a class-agnostic representation masking method and parallels localization and classification.
    Despite the advantage of not relying on an external proposal detector, both methods provide the visual features to the localization branch without fusing with textual features, and their masked foreground representation does not contain text information.
    Recently introduced UnLoc \cite{7Unloc} fuses the video and text information without any pre-extracted proposals.
    However, the fusion stage of UnLoc proceeds with simple self-attention to align both text and video modalities.
    In contrast, our approach emphasizes the importance of cross-modal fusion in integrating text and video information across the entire process.

%%%%%%%%%%%%%%%%%%%%%%%
%    Method    %
%%%%%%%%%%%%%%%%%%%%%%%
\section{Method}
\label{sec:method}
    \subsection{Problem Definition}
    \label{sec:definition}
        Given a training set of untrimmed videos $D_{train}$, each video contains the set of videos features $X = \{x_t\}^T_{t=1}$, 
        where $T$ denotes snippets (a few sequences of frames).
        The labels of each video $Y =  \{s_n, e_n, c_n\}^{N}_{n=1}$ contain $N$ action instances, where $s_n$ and $e_n$ represent the start and end points of each instance, and $c_n$ identifies the category of the action.
        For the zero-shot scenarios, the action categories in $D_{train}$ and $D_{test}$ are distinct and non-overlapping, with $D_{train} \cap D_{test} = \varnothing$. 
        ZSTAD focuses on classifying and localizing actions in untrimmed videos, specifically targeting unseen classes that were not present during the training phase.
        % ZSTAD aims to classify and localize actions in an untrimmed video focusing on unseen classes that are not seen during the training.

    \subsection{Cross-Modal Adaptation Baseline}
    \label{sec:baseline}
        Utilizing the text-video information in the overall process is crucial in the multi-modal adaptation to transfer the comprehensive semantic representation to zero-shot inference \cite{groundingdino}.
        Inspired by the previous work \cite{alignbeforefuse} that emphasizes the necessity of enhancing text-visual fusion, we introduce a cross-modal baseline that updates both text and video features in the fusion step.
        Specifically, following the previous method \cite{7Unloc}, we adopt ActionFormer \cite{ActionFormer} as an action detector.
        
        Given an untrimmed video and text, we extract video features $F^{(0)}_{vid} = \phi_{vid}(X) \in \mathbb{R}^{T\times D}$ with a video encoder $\phi_{vid}(\cdot)$ (e.g., I3D \cite{I3D}, CLIP \cite{CLIP}, and R(2+1)D \cite{R21D}), and text features $F^{(0)}_{txt} \in \mathbb{R}^{C\times D}$ with a text encoder, such as CLIP \cite{CLIP}, where $D$ denotes the dimension of the embeddings and $C$ represents the number of classes.
        We utilize "{classname}" as the text input without any prefix or contextual text prompt.
        Fig.~\ref{fig:baseline}~(a) shows the structure of our cross-modal decoder, which aggregates both text and video features by learning their joint representation.
        As shown in Fig.~\ref{fig:baseline}~(a), both the initial video features $F^{(0)}_{vid}$ and text features $F^{(0)}_{txt}$ are processed through a series of $L$ layers. Each layer consists of a multi-head self-attention (MHSA), followed by a multi-head cross-attention (X-MHA), and then refined by a feed-forward network (FFN).
        In MHSA for video features $F^{(0)}_{vid}$, we employ multi-scale visual features with multi-head local self-attention \cite{ActionFormer}.
        In each layer $l=1,\dots,L$, the features are updated through MHSA, transforming $F^{(l-1)}_{vid}$ and $F^{(l-1)}_{txt}$ to ${F'}^{(l)}_{vid}$ and ${F'}^{(l)}_{txt}$, respectively.
        Then, these updated features are passed through two X-MHA.
        For simplicity, we denote only the case with video features as the query, but both cases (video features as the query and text features as the query) are utilized.
        When the video features are utilized as the query and the text features as the key and value, the operation is formulated as follows:
        % The operation of \text{X-MHA}$(\cdot)$ with the video features $F''^{(l)}_{vid}$ after passing MHSA as a query is formulated as follows:
        \begin{equation}
            {F''}^{(l)}_{vid}= \text{X-MHA}({F'}^{(l)}_{vid}, {F'}^{(l)}_{txt}) = \text{Softmax}\left(\frac{\text{Q}({F'}^{(l)}_{vid}) \text{K}({F'}^{(l)}_{txt})^\top}{\sqrt{d}}\right) \text{V}({F'}^{(l)}_{txt}),
            \label{equ:xmha}
        \end{equation}
        where \(\text{Q}(\cdot)\), \(\text{K}(\cdot)\), and \(\text{V}(\cdot)\) represent linear projections, and \( d \) is the number of head dimension in X-MHA.
        The output features from X-MHA are denoted as ${F''}^{(l)}_{vid}$ and ${F''}^{(l)}_{txt}$.
        Finally, these updated features via cross-attention are refined by an FFN, resulting in the final updated features for the corresponding layer, denoted as $F^{(l)}_{vid}$ and $F^{(l)}_{txt}$.
        After processing through all $L$ layers, the final features are denoted as $F^{(L)}_{vid}$ and $F^{(L)}_{txt}$.

        To demonstrate the effectiveness of our cross-modal baseline, we compare it with existing foreground-based methods \cite{3STALE,6ZEETAD} on THUMOS14, as shown in Fig.~\ref{fig:baseline}~(b).
        The detailed description of the experimental setup is described in Sec.~\ref{Sec:details}.
        In the 50\%-50\% setting, our baseline achieves superior performance compared to STALE \cite{3STALE}, which adapts text prompt tuning (TPT), and ZEETAD \cite{6ZEETAD}, which applies both text prompt tuning and an Adapter \cite{adaptformer}. These results demonstrate that our baseline achieves higher performance without relying on text prompt tuning methods.
        In contrast, our baseline exhibits sub-optimal performance at the 75\%-25\% setting compared to ZEETAD \cite{6ZEETAD} with Adapter \cite{adaptformer}.
        As described in Sec.~\ref{sec:intro}, our baseline model struggles with the \textit{common-action bias issue} for actions with shared common sub-actions in the untrimmed videos.

    \subsection{Method}
    \label{sec:TICA}
\begin{figure}[!t]
        \centering
        \begin{tabular}{ccc}
            \includegraphics[width=0.4\linewidth]{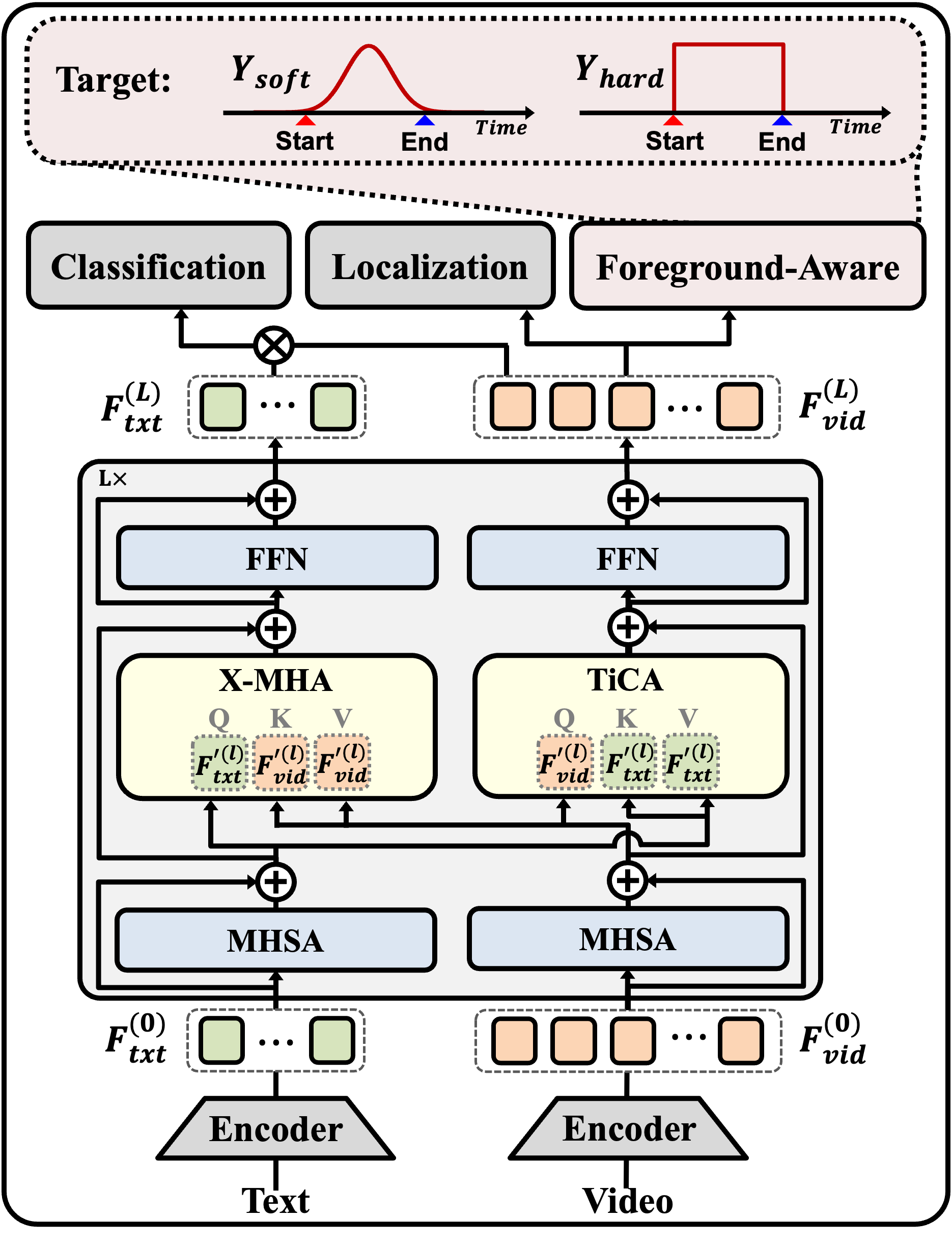} & &
            \includegraphics[width=0.4\linewidth]{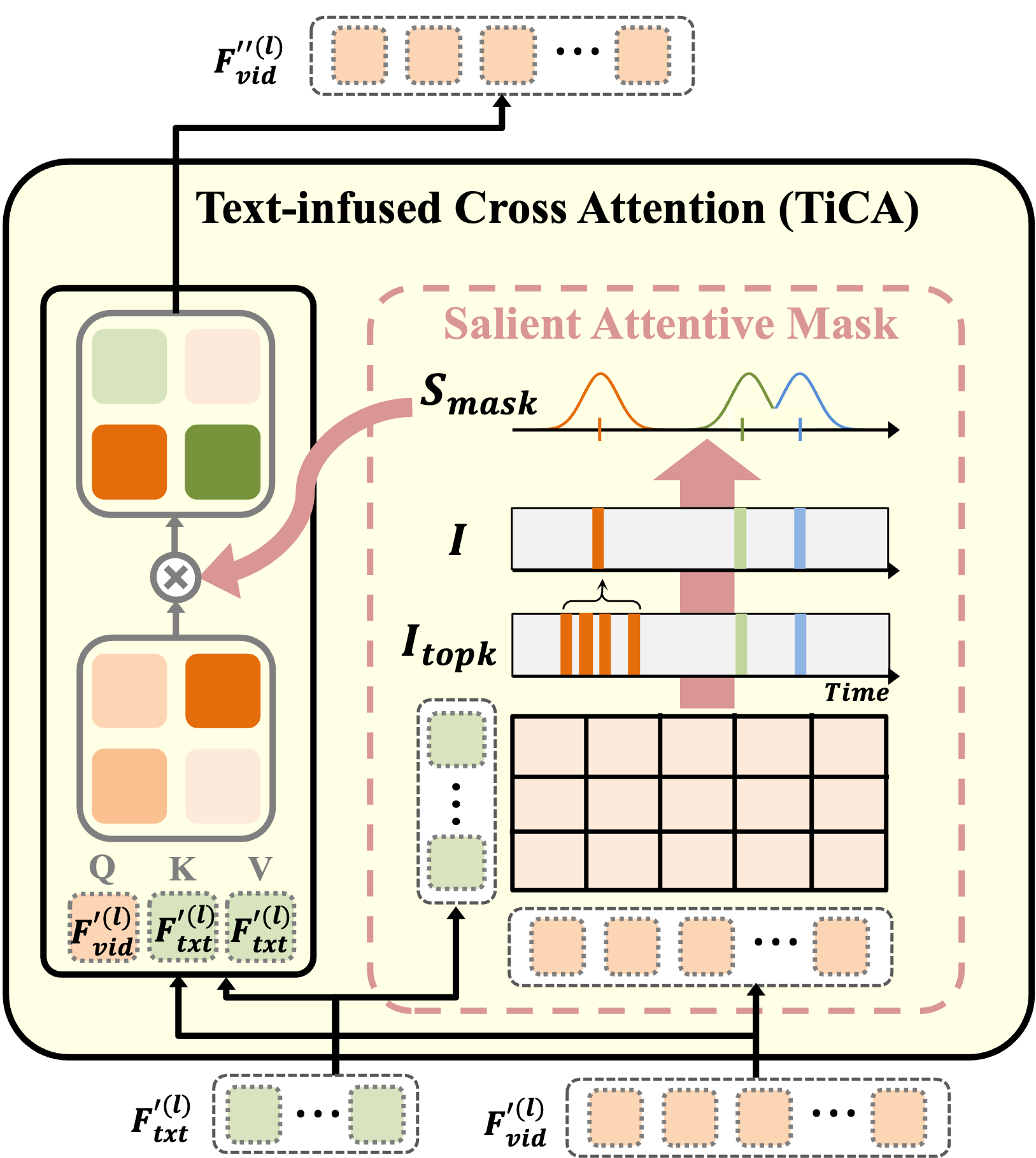} \\
            \small (a) & & 
            \small (b)\\
        \end{tabular}
    
        \caption{
        (a) Overview of our proposed Ti-FAD, which includes a foreground-aware head that suppresses the irrelevant background frames, leading the model to concentrate more on the foreground segments, and (b) TiCA that guides the text to focus on the discriminative visual features by employing SAM.}
        
        \label{fig:overview}
        \vspace{-10pt}
    \end{figure}

    In this section, we introduce the overall process of Text-infused attention and Foreground-aware Action Detection (Ti-FAD).
    We first describe Text-infused Cross Attention (TiCA) that enables the text features focus on the relevant discriminative visual features.
    Subsequently, we describe the foreground-aware head that suppresses noisy background information in the untrimmed video.
    Fig.~\ref{fig:overview} shows the overview of our proposed framework.

    % Within Ti-FAD, we first design Text-Infused Cross Attention (TiCA) that focus on th
    % Fig.~\ref{fig:overview} shows an overview of our Ti-FAD. 
    % We propose a salient attentive mask (SAM) to focus on the discriminative visual features and a foreground-aware head to reduce localization errors by suppressing background noise in the untrimmed video.

    % \begin{figure}[!t]
    %     \centering
    %     \includegraphics[width=0.8\linewidth]{figs/overview1.png}
    %     \caption{(a) Overview of the proposed Ti-FAD.
    %     Our Ti-FAD includes a salient attentive mask (SAM) in the cross-modal fusion stage and a foreground-aware head in the detection stage.
    %     In the fusion stage, SAM focuses on discriminative visual features that are distinct from other actions.
    %     In the detection stage, the foreground-aware head suppresses the irrelevant background frames, leading the model to concentrate more on the foreground segments.
    %     }
    %     \label{fig:overview}
    %     \vspace{-10pt}
    % \end{figure}

        % \paragraph{Text-Infused Cross Attention (TiCA).}
        \noindent \textbf{Text-infused Cross Attention (TiCA).}
            Our TiCA mainly aims to encourage the model to focus on the discriminative sub-actions by following steps: (1) producing the class score map using video and text features to represent text-related visual parts, (2) selecting top-k points to extract discriminative points, (3) redefining the indices by merging adjacent indices based on a dynamic threshold, (4) generating Gaussian kernels based on the redefined indices to produce Salient Attentive Mask (SAM), and (5) applying the generated SAM to cross-attention.
            
            First, we utilize a temporal class score map that incorporates information from both the text and video by computing the similarity between the video features ${F'}^{(l)}_{vid}$ and text features ${F'}^{(l)}_{txt}$ after MHSA. 
            Then, we determine the class-agnostic probability sequence by obtaining the maximum value across the class dimension $C$:
            \begin{equation}
                P_s = \underset{C}{\max} ({F'}^{(l)}_{vid} {{F'}^{(l)}_{txt}}^\top).
            \end{equation}
            The class-agnostic probability sequence $P_s=\{p_t\}_{t=1}^T$ provides a score for each time index, indicating the probability of action occurrence.
            To produce Gaussian kernels centered on where the action is probably to occur, we define $I_{topk}$ as center location candidates corresponding to the top-$k$ time indices in $P_s$ as follows:
            \begin{equation}
                I_{topk} = \{i \mid i \in \textrm{indices of top-}K \textrm{ in } P_s\},
            \end{equation}
            where $K$ is dynamically determined based on the length of the sequence $T$, calculated as a ratio $r$ of the sequence length with  $K = T \times r$.
            % (e.g., $r = 0.01$). % 빼기
            
            We redefine the indices set of center location candidates $I_{topk}$ as the average value between close centers if their distance is within a dynamic threshold $\theta(T)$, defined as $\theta(T) = \theta_{base} \cdot T / T_{init} $,
            % \begin{equation}
            %     \theta(T) =  \frac{T}{T_{init}} \theta_{base},
            % \end{equation}
            where $\theta_{base}$ is the base threshold value, and $T_{init}$ is the initial sequence length. Thus, the redefined discriminative indices set $I$ is calculated as:
            \begin{equation}
                I=\begin{cases}
                    \frac{i + j}{2} & \textrm{if } |i - j| < \theta(T) \\
                    i & \textrm{otherwise}
                \end{cases}, \hspace{20pt}\forall (i, j) \in I_{topk}.
            \end{equation}
            This redefined discriminative indices set is utilized to produce SAM value $S_{mask}$ using the kernel function (e.g., Gaussian).
            To generate a Gaussian kernel, we extract $\sigma \in \{ \sigma_i \mid i \in I \}$ from the updated features ${F'}^{(l)}_{vid}$ with a single linear layer.
            The sigma $\sigma_i$ values are obtained only from corresponding indices from the redefined discriminative indices set $I$.
            
            % For a video sequence at time step $t$, a Gaussian kernel at the $g$-th center $c_g$ is defined as follows:
            % \begin{equation}
            %     G(t; c_g, \sigma_g) = \frac{1}{Z} \exp \left( -\frac{\beta(t - c_g)^2}{2\sigma_g^2} \right), \;
            %     t \in {1, \dots, T},
            % \end{equation}
            % where $Z$ and $\beta$ are the normalizing constants, and $\sigma_g$ determines the width of the $g$-th kernel’s standard deviation. 

            % To produce kernels of different widths for each indices, we produce? $\sigma_{seq} = \phi_{sigma}(F^{'(l)}_{vid}) \in T $, where $\sigma_{seq}$ is a 1D convolutional layer.
            % In the $\sigma_{seq}$, we select the $\sigma_k$

            % The value of $\sigma_g$ is learned through a 1D convolutional layer.
            % $\sigma_{seq} = \phi_{sigma}(F^'(l)_vid)$
            To calculate the overall temporal weight across the video sequence, we sum all weights of the Gaussian kernels as:
            $F(t) = \sum_{i \in I} G(t; i, \sigma_i)$.
            Subsequently, the SAM value $S_{mask}$ is produced by a normalization process that adjusts $F(t)$ to ensure its maximum value across the temporal dimension is scaled to 1 as follows:
            \begin{equation}
                S_{mask} = \frac{F(t)}{\underset{t}{\max}(F(t))} \in \mathbb{R}^T.
            \end{equation}
            Consequently, we directly integrate the SAM value $S_{mask}$ into the attention score within the multi-head cross-attention \text{X-MHA}$(\cdot)$ as defined in Eq.~\ref{equ:xmha}, as shown in Fig.~\ref{fig:overview}~(b).
            This integration dynamically guides the text features to focus on the most relevant visual features.
            In each layer $l=1,\dots,L$, the \text{X-MHA}$(\cdot)$ is re-defined as Text-infused Cross-Attention (TiCA) and is described as follows:
            \begin{equation}
                {F''}^{(l)}_{vid} = \text{TiCA}({F'}^{(l)}_{vid}, {F'}^{(l)}_{txt}) = \text{Softmax}\left(\frac{\text{Q}({F'}^{(l)}_{vid}) \text{K}({F'}^{(l)}_{txt})^\top}{\sqrt{d}} \cdot (S_{mask} \otimes \mathbf{1}_C) \right) \text{V}({F'}^{(l)}_{txt}),
            \end{equation}
            where $\mathbf{1}_C \in \mathbb{R}^{C}$ denotes a vector of ones with dimensions corresponding to the class dimension.
            The term $S_{mask} \otimes \mathbf{1}_C \in {\mathbb{R}^{T \times C}}$ denotes the element-wise multiplication of SAM with a matrix of ones, broadcast across the class dimension.

        \noindent \textbf{Foreground-Aware Head.}
            \label{sec:head}
            Our foreground-aware head aims to suppress irrelevant background information and enhance the model’s focus on foreground action segments.
            Given the updated video feature ${F}^{(L)}_{\text{vid}}$, it is fed into a lightweight network with three layers of 1D convolutions after each feature level, inspired by the previous method \cite{ActionFormer}.
            Subsequently, the sigmoid activation function is applied to ensure that the values range from 0 to 1.
            This process produces two types of outputs: $A^{fg}_{soft} \in \mathbb{R}^{T}$ and $A^{fg}_{hard} \in \mathbb{R}^{T}$, representing the soft and hard foreground-awareness scores.
            Depending on the target values, we introduce two types of foreground-aware heads: soft foreground-aware head (S-FAD) and hard foreground-aware head (H-FAD), both designed to predict the actionness score of each snippet in the time location.
            
            For S-FAD, the target actionness score represents the normalized distance between time step $i$ and the center of the corresponding ground-truth action segment.
            We define the actionness target score using a Gaussian function $\phi(x,\mu,\sigma)$ calculated as follows:
            \begin{equation}
                Y_{soft} = \min\left( \phi(l;0,\sigma), \; \phi(r;0,\sigma) \right),\; \; l = |c-s| \; \textrm{and} \; r = |c-e|,
            \end{equation}
            where $l$ and $r$ represent the distances from time step $i$ to the start $s$ and end $e$ points of the action, respectively. 
            The mean $\mu$ is set to 0, centering the distribution around the action center, while $\sigma$ is a standard deviation that is a hyperparameter to control the spread of the Gaussian distribution.
            
            For H-FAD, we assign 1 for the foreground and 0 for the background segments.
            This binary setup directly reflects the presence or absence of action within each time snippet, making it straightforward for the model to distinguish action segments from non-action segments. The target value $Y_{hard}$ is defined as follows:
            \begin{equation}
                Y_{hard} = \mathbbm{1}_{[s \leq i \leq e]}.
            \end{equation}
            % todo: otherwise: 0 추가하기 ?
            % This binary setup directly reflects the presence or absence of action, enhancing the model to focus on distinguishing action from non-action segments.
            To optimize both aspects simultaneously, we compute the foreground-aware loss $\mathcal{L}_{fg}$ as follows:
            \begin{equation}
                \mathcal{L}_{fg} = \alpha \mathcal{L}_{soft}(A_{soft}^{fg},Y_{soft}) + \beta \mathcal{L}_{hard}(A_{hard}^{fg},Y_{hard}),
            \end{equation}
            where both loss functions $\mathcal{L}_{soft}$ and $\mathcal{L}_{hard}$ utilize  binary cross-entropy loss. Here, $\alpha$ and $\beta$ are hyper-parameters to control trade-off.
            % The $F_{soft}^{fg}$ and $F_{hard}^{fg}$ are feature sequences for the target $Y_{soft}$ and $Y_{hard}$, respectively.
            During inference, we multiply both scores $A_{soft}^{fg}$ and $A_{hard}^{fg}$ to the classification scores to suppress the irrelevant information of the actions.
            % This foreground-aware loss $\mathcal{L}_{fg}$ enables the model to effectively learn both fine-grained and coarse aspects of the foreground segments.
            % During inference, we multiply both features to the class logits to reduce the probability of the predicted boundaries for the background class, thus suppressing the irrelevant to the actions, followed by \cite{focalloss}.
            % This allows Non-Maximum Suppression (NMS) to effectively filter out low-quality boundaries, resulting in precise localization.

    \subsection{Training and Inference}
        % \paragraph{Training.}
        \noindent \textbf{Training.}
            For localization, we utilize the localization head similar to the foreground-aware head, but it predicts the distance $(d^s_t, d^e_t)$ from time step $t$ to the action boundaries following the anchor-free method \cite{ActionFormer}.
            We optimize the distances to the action boundaries with the DIoU loss \cite{DIoUloss}, denoted as $\mathcal{L}_{loc}$.
            For classification, we compute similarity scores as followed by the standard zero-shot settings \cite{2EffPrompt,3STALE,6ZEETAD,7Unloc,1ZSTAD}.
            Specifically, the updated text features $F_{txt}^{(L)}$ are fed into simple projection $\Phi_{proj}(\cdot)$ and the classification output is computed as: $C_{cls} = \Phi_{proj}(F^{(L)}_{txt}) \cdot {F^{(L)}_{vid}}^\top,$
            where $C_{cls} \in \mathbb{R}^{T\times C}$ feature snippet represents the probability of action categories at time step $t$. 
            We employ the focal loss \cite{focalloss} to recognize action categories, denoted as $\mathcal{L}_{cls}$.
            % For the regression head, the model predicts the distance $(d^t_s, d^t_e)$ from time step $t$ to the action boundaries following the anchor-free method \cite{ActionFormer}. 
            % % This head has the same structure as the classification head, except that the activation function is ReLU. 
            % We optimize the distances to the action boundaries with the DIoU loss \cite{DIoUloss}, denoted as $\mathcal{L}_{reg}$.
            The total objective function combined with the foreground-aware loss discussed in Sec.~\ref{sec:head} is defined as follows:
            $\mathcal{L} = \sum{(\frac{\lambda_c}{T_+} \mathcal{L}_{cls} +\frac{\lambda_l}{T_+} \mathcal{L}_{loc}+\frac{\lambda_f}{T_+}\mathcal{L}_{fg})},$ 
            where $T_+$ represents the total number of positive samples. The $\lambda_c$, $\lambda_l$, and $\lambda_f$ represent the hyper-parameters to control trade-off.
        
        % \paragraph{Inference.}
        \noindent \textbf{Inference.}
            The model infers $(d_t^s, d_t^e, p(c_t))$ at each time step $t$.
            The $d_t^s$ and $d_t^e$ are the distance from time step $t$ to the start and end points, respectively.
            Here, $p(c_t)$ is the action confidence score. 
            The redundant proposals are removed by SoftNMS \cite{softnms} to obtain the final action.

%%%%%%%%%%%%%%%%%%%%%%%
%    Experiments    %
%%%%%%%%%%%%%%%%%%%%%%%

\section{Experiments}
    \subsection{Experiment Settings}
    \label{sec:experiment_settings}
        % \paragraph{Datasets.}
        \noindent \textbf{Datasets.}
            We conduct experiments on THUMOS14 \cite{THUMOS14}, and ActivityNet~v1.3 \cite{ActivityNet}, two benchmark datasets commonly used in ZSTAD. 
            THUMOS14 consists of 20 sports action classes, containing 200 training and 213 testing videos. 
            ActivityNet~v1.3 contains 200 daily action classes and a total of 19,994 videos. 
            We split the training, validation, and testing in the ratio 2:1:1 according to the standard setting \cite{2EffPrompt}. 
            For the zero-shot setting, we assume two situations as in \cite{2EffPrompt}: 50\%-50\% setting (training for 50\% of the action categories and testing for the remaining 50\%), 75\%-25\% setting (training for 75\% of the action categories and testing for the remaining 25\%). 
            To make it statistically robust, we utilize 10 random splits and average them in the final performance.

        % \paragraph{Evaluation Metric.}
        \noindent \textbf{Evaluation Metric.}
            We utilize mean Average Precision (mAP) as an evaluation metric.
            The mAP is calculated by averaging the precisions at different temporal intersection over union (tIoU) thresholds.
            The tIoU thresholds are set at intervals of 0.1 from 0.3 to 0.7 ([0.3:0.1:0.7]) for THUMOS14, and at intervals of 0.05 from 0.5 to 0.95 ([0.5:0.05:0.95]) for ActivityNet~v1.3.
            % The tIoU thresholds are set at intervals from 0.3 to 0.7 with a step size of 0.1 ([0.3:0.1:0.7]) and from 0.5 to 0.95 with a step size of 0.05 ([0.5:0.05:0.95]) for THUMOS14 and ActivityNet~v1.3, respectively.

        % \paragraph{Implementation Details.}
        \noindent \textbf{Implementation Details.}
            \label{Sec:details}
            % For the video encoder, we extract video features using the ex method \cite{3STALE, 6ZEETAD}. 
            Following the existing methods \cite{2EffPrompt,3STALE,6ZEETAD,7Unloc}, we employ two-stream I3D \cite{I3D} and CLIP \cite{CLIP} models to extract video features.
            The two-stream I3D features are concatenated for the video inputs.
            For THUMOS14, video features are extracted from 16 frames as a segment using a sliding window with a stride of 4.
            For ActivityNet~v1.3, features are extracted with a stride of 16 and downsampled to 128 dimensions.
            For the text encoder, we adopt the frozen pre-trained CLIP model \cite{CLIP} as the text encoder, using ViT-B/16 and ViT-L/14.
            Our model is trained for 20 epochs on THUMOS14 and 15 epochs on ActivityNet~v1.3 using Adam with 5 epochs of linear warmup.
            The initial learning rate is 0.0001, updated with MultiStepLR for THUMOS14 and cosine annealing \cite{cosine_schedule} for ActivityNet~v1.3, respectively.
            The hyperparameters for $\alpha$, $\beta$, $\lambda_l$, and $\lambda_f$ are set to 1, while $\lambda_c$ is set to 0.5 for all datasets.
            All experiments are conducted with a single NVIDIA RTX A6000 GPU.

\begin{table*}[!t]
% \vspace{-30pt}
\caption{\small Performance comparison with the state-of-the-art methods on THUMOS14 and ActivityNet~v1.3.  Average mAP is calculated to evaluate performance at different tIoU thresholds: [0.3:0.1:0.7] for THUMOS14 and [0.5:0.05:0.95] for ActivityNet~v1.3. $^\dagger$ represents using the prompt ensemble.}
\label{tab:thumos}
\vspace{-4pt}
\centering
\renewcommand{\arraystretch}{1.1}
\resizebox{\linewidth}{!}{
\begin{tabular}{clc|cc|cccccc|cccc}
\toprule[1.5pt]
\noalign{\smallskip}
\multirow{2.5}{*}{Train Split} 
& \multicolumn{1}{l}{\multirow{2.5}{*}{Model}} 
% & \multirow{2.5}{*}{\shortstack{Foreground\\Free}} 
& \multirow{2.5}{*}{\shortstack{Prompt\\ Tuning}} 
& \multicolumn{2}{c}{Feature} 
& \multicolumn{6}{c}{THUMOS14} 
& \multicolumn{4}{c}{ActivityNet v1.3} \\
\noalign{\smallskip}
\cline{4-15}
\noalign{\smallskip}
 & & & Video & Text & 0.3 & 0.4 & 0.5 & 0.6 & 0.7 & Avg & 0.5 & 0.75 & 0.95 & Avg\\
\noalign{\smallskip}
\hline
\hline
\noalign{\smallskip}
\multirow{13}{*}{\shortstack{50\% Seen\\ 50\% Unseen}}  
% \multirow{5}{*}{Foreground-based} 
% & \multicolumn{13}{l}{\textit{Foreground-based}} &&&&&&&&&&&&& \\
 & B-II \cite{3STALE}  & \cmark & CLIP-B \cite{CLIP} & CLIP-B \cite{CLIP} & 21.0 & 16.4 & 11.2 & 6.3 & 3.2 & 11.6 & 25.3 & 13.0 & 3.7 & 12.9 \\
 & B-I \cite{3STALE}  & \cmark & CLIP-B \cite{CLIP} & CLIP-B \cite{CLIP} & 27.2 & 21.3 & 15.3 & 9.7 & 4.8 & 15.7 & 28.0 & 16.4 & 1.2 & 16.0 \\
& EffPrompt \cite{2EffPrompt} & \cmark & I3D \cite{I3D} & CLIP-B\cite{CLIP} & 37.2 & 29.6 & 21.6 & 14.0 & 7.2 & 21.9 & 32.0 & 19.3 & 2.9 & 19.6 \\
& STALE \cite{3STALE} & \cmark & I3D \cite{I3D} & CLIP-B \cite{CLIP} & 38.3 & 30.7 & 21.2 & 13.8 & 7.0 & 22.2 & 32.1 & 20.7 & \textbf{5.9} & 20.5 \\
& UnLoc-B \cite{7Unloc} & \xmark & CLIP-B \cite{CLIP} & CLIP-B \cite{CLIP} & - &- &- &- &- &- & 36.9 & - & - & - \\
& UnLoc-L \cite{7Unloc} & \xmark & CLIP-L \cite{CLIP} & CLIP-L \cite{CLIP} & - &- &- &- &- &- & 43.2 & - & - & - \\
& UnLoc-L \cite{7Unloc}$^{\dagger}$ & \xmark & CLIP-L \cite{CLIP} & CLIP-L \cite{CLIP} & - &- &- &- &- &- & 43.7 & - & - & - \\
% & \xmark  & MUPPET \cite{} & CLIP \cite{CLIP}& 40.1 & - & 22.8 & - & 8.1 & 24.8 \\
& ZEETAD \cite{6ZEETAD} & \cmark & I3D \cite{I3D} & CLIP-B \cite{CLIP} & 45.2 & 38.8 & 30.8 & 22.5 & 13.7 & 30.2 & 39.2 & 25.7 & 3.1 & 24.9 \\
\noalign{\smallskip}
\cline{2-15}
\noalign{\smallskip}
% & \multicolumn{13}{l}{\textit{Foreground-free}} &&&&&&&&&&&&& \\
% & \cmark & \textbf{TA-FAN (Ours)} & \xmark & CLIP \cite{CLIP} & ? & ? & ? & ? & ? & ? & ? & ? & ? & ? \\
\rowcolor[gray]{0.92} \cellcolor{white} & \textbf{Baseline (Ours)} & \xmark & I3D \cite{I3D} & CLIP-B \cite{CLIP} & 55.9 & 47.5 & 35.9 & 22.7 & 10.5 & 34.5 &  44.1 & 26.1 & 3.1 & 26.6 \\
\rowcolor[gray]{0.92} \cellcolor{white} & \textbf{Ti-FAD (Ours)} & \xmark & CLIP-B \cite{CLIP} & CLIP-B \cite{CLIP} & 44.3 & 36.8 & 27.7 & 18.2 & 9.4 & 27.3 & 50.4 & 32.1 &  5.2 & 31.7 \\
\rowcolor[gray]{0.92} \cellcolor{white} & \textbf{Ti-FAD (Ours)} & \xmark & CLIP-L \cite{CLIP} & CLIP-L \cite{CLIP} & 43.7 & 36.3 & 27.6 & 18.2 & 10.0 & 27.2 & 51.0 & 32.6 & 4.8 & 32.1 \\
\rowcolor[gray]{0.92} \cellcolor{white} & \textbf{Ti-FAD (Ours)} & \xmark & I3D \cite{I3D} & CLIP-B \cite{CLIP} & \textbf{57.0} & \textbf{51.4} & \textbf{43.3} & \textbf{33.0} & \textbf{21.2} & \textbf{41.2} & 50.6 & 32.2 & 5.2 & 32.0 \\
\rowcolor[gray]{0.92} \cellcolor{white} & \textbf{Ti-FAD (Ours)} & \xmark & I3D \cite{I3D} & CLIP-L \cite{CLIP} & 56.7 & 50.8 & 42.4 & 32.3 & 20.8 & 40.6 & \textbf{50.8} & \textbf{32.6} & \textbf{5.6} & \textbf{32.3} \\
% & \textbf{TA-FAN (Ours)} & \xmark & R(2+1)D \cite{R21D} & - &- &- &- &- &- & \textbf{?} & \textbf{?} & \textbf{?} & \textbf{32.1} \\
\noalign{\smallskip}
\hline
\noalign{\smallskip}
\multirow{13}{*}{\shortstack{75\% Seen\\ 25\% Unseen}}
% \multirow{4}{*}{Foreground-based} 
% & \multicolumn{13}{l}{\textit{Foreground-based}} &&&&&&&&&&&&& \\
& B-II \cite{3STALE} & \cmark & CLIP-B \cite{CLIP} & CLIP-B \cite{CLIP} & 28.5 & 20.3 & 17.1 & 10.5 & 6.9 & 16.6 & 32.6 & 18.5 & 5.8 & 19.6 \\
& B-I \cite{3STALE} & \cmark & CLIP-B \cite{CLIP} & CLIP-B \cite{CLIP} & 33.0 & 25.5 & 18.3 & 11.6 & 5.7 & 18.8 & 35.6 & 20.4 & 2.1 & 20.2 \\
& EffPrompt \cite{2EffPrompt} & \cmark & I3D \cite{I3D} & CLIP-B \cite{CLIP} & 39.7 & 31.6 & 23.0 & 14.9 & 7.5 & 23.3 & 37.6 & 22.9 & 3.8 & 23.1 \\
& STALE \cite{3STALE} & \cmark & I3D \cite{I3D} & CLIP-B \cite{CLIP} & 40.5 & 32.3 & 23.5 & 15.3 & 7.6 & 23.8 & 38.2 & 25.2 & 6.0 & 24.9 \\
& UnLoc-B \cite{7Unloc} & \xmark & CLIP-B \cite{CLIP} & CLIP-B \cite{CLIP} & - &- &- &- &- &- & 40.2 & - & - & - \\
& UnLoc-L \cite{7Unloc} & \xmark & CLIP-L \cite{CLIP} & CLIP-L \cite{CLIP} & - &- &- &- &- &- & 47.4 & - & - & - \\
& UnLoc-L \cite{7Unloc}$^{\dagger}$ & \xmark & CLIP-L \cite{CLIP} & CLIP-L \cite{CLIP} & - &- &- &- &- &- & 48.8 & - & - & - \\
& ZEETAD \cite{6ZEETAD} & \cmark & I3D \cite{I3D} & CLIP-B \cite{CLIP} & 61.4 & 53.9 & 44.7 & 34.5 & 20.5 & 43.2 & 51.0 & 33.4 & 5.9 & 32.5 \\
\noalign{\smallskip}
\cline{2-15}
\noalign{\smallskip}
% & \multicolumn{13}{l}{\textit{Foreground-free}} &&&&&&&&&&&&& \\
% & \textbf{TA-FAN (Ours)} & \cmark & \xmark & CLIP \cite{CLIP} & ? & ? & ? & ? & ? & ? \\
\rowcolor[gray]{0.92} \cellcolor{white} & \textbf{Baseline (Ours)} & \xmark & I3D \cite{I3D} & CLIP-B \cite{CLIP} & 59.1 & 50.9 & 39.3 & 25.7 & 12.2 & 37.4 & 47.0 & 27.2 & 3.8 & 28.3 \\
\rowcolor[gray]{0.92} \cellcolor{white} & \textbf{Ti-FAD (Ours)} & \xmark & CLIP-B \cite{CLIP} & CLIP-B \cite{CLIP} & 47.6 & 40.0 & 30.5 & 19.8 & 10.5 & 29.7 & 53.6 & 34.1 & 5.4 & 33.8 \\
\rowcolor[gray]{0.92} \cellcolor{white} & \textbf{Ti-FAD (Ours)} & \xmark & CLIP-L \cite{CLIP} & CLIP-L \cite{CLIP} & 48.3 & 40.9 & 30.8 & 21.1 & 11.7 & 30.6 & 54.5 & 35.2 & 5.3 & 34.5 \\
\rowcolor[gray]{0.92} \cellcolor{white} & \textbf{Ti-FAD (Ours)} & \xmark & I3D \cite{I3D} & CLIP-B \cite{CLIP} & 64.0 & 58.5 & \textbf{49.7} & 37.7 & 24.1 & 46.8 & \textbf{53.8} & 34.8 & \textbf{7.0} & \textbf{34.7}\\
\rowcolor[gray]{0.92} \cellcolor{white} & \textbf{Ti-FAD (Ours)} & \xmark & I3D \cite{I3D} & CLIP-L \cite{CLIP} & \textbf{64.8} & \textbf{58.8} & 49.6 & \textbf{38.3} & \textbf{24.3} & \textbf{47.3} & 53.7 & \textbf{34.9} & 6.0 & 34.4 \\

\bottomrule[1.5pt]
\noalign{\smallskip}
\end{tabular}}
\vspace{-13pt}
\end{table*}

    \subsection{Main Results}
        We compare our cross-modal baseline and Ti-FAD with state-of-the-art ZSTAD methods \cite{2EffPrompt,3STALE,6ZEETAD,7Unloc} by computing the average mAP at different tIoUs. 
        Table~\ref{tab:thumos} shows the performance comparison on THUMOS14 and ActivityNet~v1.3.
        Our baseline achieves superior performance for the 50\%-50\% setting, indicating the robustness of our baseline, as it effectively integrates text information, enabling better adaptation to unseen scenarios.
        However, for the 75\%-25\% setting, the performance of our baseline is marginally inferior to ZEETAD \cite{6ZEETAD}.
        In contrast, Ti-FAD with I3D features achieves state-of-the-art performance for both the 50\%-50\% and 75\%-25\% settings, particularly at tIoU thresholds of 0.5, 0.6, and 0.7 on THUMOS14.
        Even with CLIP as a video encoder, Ti-FAD still shows competitive performance compared to the previous methods using I3D features.

    \renewcommand{\arraystretch}{1.5}
\begin{table}[!t]
    \caption{Analysis of contributions of each component on THUMOS14.}
    \centering
    \resizebox{0.57\linewidth}{!}{
    \begin{tabular}{c|c|ccc|c|c}
    \noalign{\smallskip}
    \toprule[1.5pt]
    % \noalign{\smallskip}
    \multirow{2}{*}{Row} & \multirow{2}{*}{Method} & \multirow{2}{*}{SAM} & 
    \multirow{2}{*}{S-FAD} & \multirow{2}{*}{H-FAD} & \multicolumn{2}{c}{mAP@AVG}\\

    % \noalign{\smallskip}
    \cline{6-7}
    % \noalign{\smallskip}
    & & & & & 50\%-50\% & 75\%-25\% \\
    % \noalign{\smallskip}
    \hline
    \hline
    % \noalign{\smallskip}
    1 & Baseline & & &  & 34.5  & 37.4 \\
    % \noalign{\smallskip}
    \hline
    % \noalign{\smallskip}
    2 & \multirow{7}{*}{Ti-FAD} & \checkmark & & & 35.3 & 40.0 \\
    3  & & & \checkmark & &  36.1 &  39.9 \\
    4  & & & & \checkmark &  38.4 &  43.0 \\
    \cline{3-7}
    5  & & \checkmark & \checkmark &  & 35.9 & 40.1 \\
    6  & &  & \checkmark & \checkmark  & 37.4 & 43.2  \\
    7  & & \checkmark & & \checkmark  & 40.2  & 45.2  \\
    \cline{3-7}
    8  & & \checkmark & \checkmark & \checkmark  & \textbf{41.2} & \textbf{46.8}\\
    \bottomrule[1.5pt]
    % \noalign{\smallskip}
    \end{tabular}}
    \label{tab:component}
    \vspace{-12pt}
\end{table}

    \begin{table}[!t]
        \centering
        % \vspace{-5pt}
        \caption{Analysis of X-MHA operation in TiCA module on THUMOS14.}
        \vspace{3pt}
        \label{tab:tica_thumos}
        \resizebox{0.67\linewidth}{!}{
        \begin{tabular}{c|cccc|cccc}
        % \noalign{\smallskip}   
        \toprule[1.5pt]
        % \noalign{\smallskip}
        \multirow{3.5}{*}{Method} & \multicolumn{8}{c}{mAP@tIoU (\%)} \\
        \cline{2-9}
        & \multicolumn{4}{c|}{50\%-50\%} & \multicolumn{4}{c}{75\%-25\%} \\
        % \noalign{\smallskip}
        \cline{2-9}
        % \noalign{\smallskip}
        & 0.3 & 0.5 & 0.7 & Avg & 0.3 & 0.5 & 0.7 & Avg \\
        % \noalign{\smallskip}
        \hline
        \hline
        % \noalign{\smallskip}
        Baseline & 55.9 & 35.9 & 10.5 & 34.5 & 59.1 & 39.3 & 12.2 & 37.4 \\
        Text-to-vision & \textbf{57.4} & 42.5 & 20.0 & 40.6 & 62.3 & 47.8 & 23.6 & 45.4 \\
        Vision-to-text (Ours) & 57.0 & \textbf{43.3} & \textbf{21.2} & \textbf{41.2} & \textbf{64.0} & \textbf{49.7} & 24.1 & \textbf{46.8} \\
        Both & 56.2 & 42.8 & \textbf{21.2} & 40.7 & 63.6 & 48.8 & \textbf{24.5} & 46.5 \\
        \noalign{\smallskip}
        \bottomrule[1.5pt]
        \noalign{\smallskip}
        \end{tabular}}
        \vspace{-10pt}
    \end{table}% 

    \subsection{Further Analysis}
    % \paragraph{Component Analysis of Ti-FAD.}
    \noindent \textbf{Component Analysis of Ti-FAD.}
    Table~\ref{tab:component} shows a comprehensive component analysis of our Ti-FAD on THUMOS14. 
    The table evaluates the impact of different components, including SAM, S-FAD, and H-FAD on the performance of the model.
    The baseline performance without any additional components is reported in Row 1.
    Rows 2-4 evaluate the contribution of each individual component.
    As shown in Table~\ref{tab:component}, 
    we first observe that employing SAM (Row 2) to the cross-modal alignment process of the baseline (Row 1) enhances the performance by +0.8\% for the 50\%-50\% setting and +2.6\% for the 75\%-25\% setting, which means that applying only SAM contributes to better performance.
    In Row 3 and 4, we recognize that S-FAD increases the baseline performance by 1.6\%, and H-FAD by 3.9\% for the 50\%-50\% setting.
    These results indicate that S-FAD and H-FAD encourage a background suppression effect by focusing on the class-agnostic action features in the untrimmed videos.
    % As shown in Row 5 and 7, by incorporating a S-FAD that emphasizes the foreground to SAM, an enhancement of 0.6\% was observed, and a 2.9\% improvement followed the integration of a H-FAD. 
    Particularly, in the 75\%-25\% setting, incorporating a H-FAD that emphasizes the foreground to SAM enhances the performance of the baseline from 37.4\% to 45.2\% (Row 7).
    It indicates the need to separate the foreground from the background.
    When incorporating all the components, our model boosts the best performance at 41.2\% and 46.8\% in 50\%-50\% and in 75\%-25\% settings, respectively.

    \noindent \textbf{Analysis of X-MHA Operation in TiCA Module.}
    We investigate the impact of the X-MHA direction in the TiCA module, as shown in Table~\ref{tab:tica_thumos}.
    We compare the performance with three approaches: using $S_{mask}$ as an attention bias for text-to-vision cross-attention, vision-to-text cross-attention, and both directions of cross-attention. 
    To apply text-to-vision cross-attention, we transpose $S_{mask} \otimes \mathbf{1}_C$ in Eq. (6). 
    Our model shows similar performance regardless of whether $S_{mask}$ is used for text-to-vision or vision-to-text cross-attention. 
    The results indicate that the most crucial part of our TiCA is SAM, and the choice between text-to-vision and vision-to-text cross-attention is less critical.

\begin{table}[!t]
    \caption{Ablation studies of our Ti-FAD on THUMOS14 in the 50\%-50\% setting.}
    \vspace{-5pt}
    \label{tabig:mask}
    \centering
    \begin{tabular}{>{\centering\arraybackslash}m{.4\linewidth} >{\centering\arraybackslash}m{.4\linewidth}}
    
    % {\centering\arraybackslash}m{.32\linewidth}}
        \begin{subtable}{\linewidth}
            \centering
            \vspace{-5pt}
            \caption{Kernel design of SAM.}
            \vspace{-5pt}
            \label{tab:design}
            \resizebox{0.9\linewidth}{!}{
            \begin{tabular}{c|cccc}
            \toprule[1.5pt]
            \multirow{2}{*}{Kernel} & \multicolumn{4}{c}{mAP@tIoU (\%)} \\
            \cline{2-5}
            & 0.3 & 0.5 & 0.7 & Avg \\
            \hline
            \hline
            Tophat & 57.0 & 43.0 & 20.5 & 40.9 \\
            Cauchy & \textbf{57.7} & 43.0 & 20.6 & 41.1 \\
            \textbf{Gaussian} & 57.0 & \textbf{43.3} & \textbf{21.2} & \textbf{41.2} \\
            \bottomrule[1.5pt]
            \end{tabular}
            
        }
        \vspace{-5pt}
        \end{subtable} &
        \begin{subtable}{\linewidth}
            \centering
            \vspace{-5pt}
            \caption{Structure of SAM.}
            \vspace{-5pt}
            \label{tab:structure}
            \resizebox{0.85\linewidth}{!}{
            \begin{tabular}{c|cccc}
            % \noalign{\smallskip}   
            \toprule[1.5pt]
            % \noalign{\smallskip}
            \multirow{2}{*}{Type} & \multicolumn{4}{c}{mAP@tIoU(\%)} \\
            % \noalign{\smallskip}
            \cline{2-5}
            % \noalign{\smallskip}
            & 0.3 & 0.5 & 0.7 & Avg \\
            % \noalign{\smallskip}
            \hline
            \hline
            % \noalign{\smallskip}
            Sum & 57.1 & 42.1 & 20.1 & 40.5 \\
            Mul & 56.7 & 42.9 & 20.8 & 40.9 \\
            Wsum & \textbf{58.0} & 42.9 & 20.4 & 41.0 \\
            \textbf{Wmul} & 57.0 & \textbf{43.3} & \textbf{21.2} & \textbf{41.2}\\
            % \noalign{\smallskip}
            \bottomrule[1.5pt]
            \end{tabular}
        }
        \vspace{-5pt}
        \end{subtable} \\
        \vspace{-20pt}
        \begin{subtable}{0.97\linewidth}
            \centering
            \caption{Sigma ($\sigma$) of Gaussian mask.}
            \vspace{-5pt}
            \label{tab:sigma}
            \resizebox{0.959\linewidth}{!}{
            \begin{tabular}{c|cccc}
            \toprule[1.5pt]
            \multirow{2}{*}{Sigma ($\sigma$)} & \multicolumn{4}{c}{mAP@tIoU (\%)} \\
            \cline{2-5}
            & 0.3 & 0.5 & 0.7 & Avg \\
            \hline
            \hline
            $\sigma=0.1$ & 56.6 & 43.1 & 21.1 & 40.9 \\
            $\sigma=0.5$ & 56.8 & 42.9 & 20.9 & 40.8 \\
            $\sigma=1.0$ & 56.8 & 43.1 & \textbf{21.2} & 41.1 \\
            \textbf{Learnable} & \textbf{57.0} & \textbf{43.3} & \textbf{21.2} & \textbf{41.2} \\
            \bottomrule[1.5pt]
            \end{tabular}}
        \end{subtable} &
        \vspace{-20pt}
        \begin{subtable}{\linewidth}
            \centering
            \caption{Text prompt tuning (TPT).}
            \vspace{-5pt}
            \label{tab:prompt}
            \resizebox{\linewidth}{!}{
            \begin{tabular}{c|cccc}
            \toprule[1.5pt]
            \multirow{2}{*}{Type} & \multicolumn{4}{c}{mAP@tIoU (\%)} \\
            \cline{2-5}
            & 0.3 & 0.5 & 0.7 & Avg \\
            \hline
            \hline
            EffPrompt \cite{2EffPrompt} & 56.7 & 42.1 & 20.3 & 40.4 \\
            TPT (50) \cite{TPT} & 56.6 & 42.9 & 20.2 & 40.5 \\
            TPT (100) \cite{TPT} & \textbf{57.1} & \textbf{43.3} & 21.0 & 41.1 \\
            \textbf{w/o TPT} & 57.0 & \textbf{43.3} & \textbf{21.2} & \textbf{41.2} \\
            \bottomrule[1.5pt]
            \end{tabular}}
        \end{subtable}
    \end{tabular}
    \vspace{-25pt}
\end{table}

    \noindent \textbf{Ablations on Kernel Design of SAM.}
        In Table~\ref{tabig:mask}~(a), we experiment with different kernel designs for SAM to understand their impact on performance.
        We test the kernels including Tophat, Cauchy, and Gaussian.
        The results indicate that our approach is robust to the design of the kernel since Ti-FAD achieves similar performance utilizing each kernel.
        The Gaussian kernel consistently yields the best result with an average mAP of 41.2\%, thereby we select the Gaussian kernel for our final model.

    \noindent \textbf{Ablations on the Structure of SAM.}
        We investigate the impact of different application structures for combining SAM with visual features in Table~\ref{tabig:mask}~(b). Sum and Mul indicate the structure of reflecting the mask on the visual feature fed as input to the X-MHA operation, via element-wise sum (Row 1) and element-wise multiplication (Row 2). Wsum and Wmul represent the application of a mask to attention weights within the X-MHA operation by adding (Row 3) and multiplying (Row 4). We observe that the performance of Ti-FAD is not substantially influenced by different types of masks, with the best performance achieved by multiplying the mask by the attention weights.
        
    % \paragraph{Ablations on Sigma of Gaussian.}
    \noindent \textbf{Ablations on Sigma of Gaussian.}
        We analyze the performance of different $\sigma$ values, which determine the width of the Gaussian kernel.
        As shown in Table~\ref{tabig:mask}~(c), we experiment with fixed $\sigma$ values of 0.1, 0.5, and 1.0, as well as a learnable $\sigma$.
        Our findings indicate that allowing $\sigma$ to be a learnable parameter yields the best performance, with an average mAP of 41.2\%.
        A learnable $\sigma$ allows the model to dynamically adjust to the specific temporal characteristics of each action.
        During our experiments, we observe that the learnable $\sigma$ values converge within the range of 0.1 to 1.
        % 시그마 0.1: 4시그마 범위로 0.053초
        % 시그마 0.5: 4시그마 범위로 0.267초
        % 시그마 1.0: 4시그마 범위로 0.533초 약 0.5초

        % Our model set this sigma as a learnable parameter because each action has a different length, and we found that the sigma value ranges from 0 to 1으로 수렴한다고. 
        % To compare performance based on a fixed sigma value, we experiment with values of 0.1, 0.5, and 1.0 in Table~\ref{tabig:mask}~(c).
        % Furthermore, as described in Sec.~\ref{Sec:details}, the visual features extracted from THUMOS14 are 16 consecutive frames with 4 strides, so a sigma of 0.5 represents about 0.3 seconds in real video time.
        % Results show that the best performance is observed when the $\sigma$ of the kernel is a learnable parameter.
        % 시그마 0.1: 4시그마 범위로 0.053초
        % 시그마 0.5: 4시그마 범위로 0.267초
        % 시그마 1.0: 4시그마 범위로 0.533초 약 0.5초
        
    % \paragraph{Ablations on the Strategy of Text Prompt Tuning.}
    \noindent \textbf{Ablations on the Strategy of Text Prompt Tuning.}
        We investigate the effect of different text prompt tuning (TPT) strategies on the performance of Ti-FAD in Table~\ref{tabig:mask}~(d).
        We compare the performance of Ti-FAD with EffPrompt \cite{2EffPrompt}, TPT (50) \cite{TPT}, and TPT (100) \cite{TPT} methods that add learnable embeddings of size 50 and 100, respectively, after the text embeddings on CLIP text encoder.
        Additionally, we evaluate the model without any TPT.
        The results demonstrate that Ti-FAD maintains increased performance regardless of the text prompt tuning strategy.
        Additionally, our model achieves the highest average mAP of 41.2\% without text prompt tuning.
        This observation highlights the ability of Ti-FAD to effectively leverage textual information without the need for extensive prompt tuning.
    
\begin{figure}[!t]
            \centering
            \includegraphics[width=0.87\linewidth]{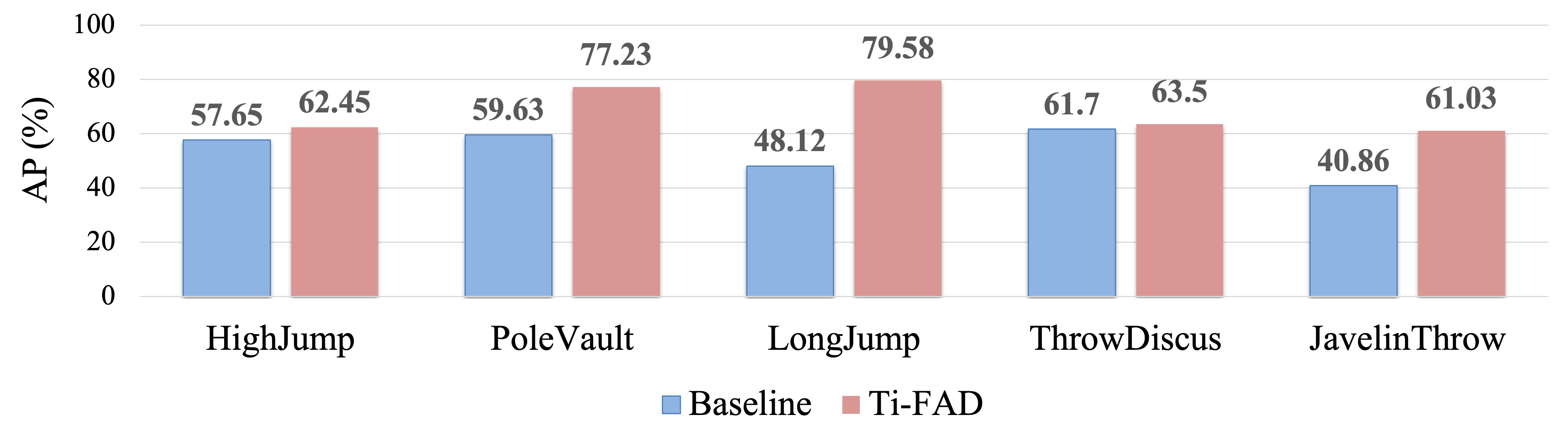}
            \caption{Per-unseen class AP (\%) at tIoU threshold 0.5 on THUMOS14.}
            \label{fig:per-ap}
        \end{figure}

        % \paragraph{Per-Unseen Class AP Comparison.}
        \noindent \textbf{Per-Unseen Class AP Comparison.}
        Fig. \ref{fig:per-ap} demonstrates the per-class Average Precision (AP) comparison between our baseline model and Ti-FAD at a tIoU threshold of 0.5 on THUMOS14.
        Ti-FAD outperforms the baseline, particularly in action categories that include common sub-actions (e.g., \textit{Running}).
        For example, in the \textit{PoleVault} category, Ti-FAD achieves an AP of 77.23\%, significantly higher than the baseline's 59.63\%.
        Similarly, in the \textit{LongJump} category, Ti-FAD's AP is 79.58\%, compared to the baseline's 48.12\%.
        These improvements highlight the ability of Ti-FAD to focus on discriminative sub-actions and suppress irrelevant background information.

    \subsection{Qualitative Results}
\begin{figure}[!t]
            \centering
            \includegraphics[width=1.0\linewidth]{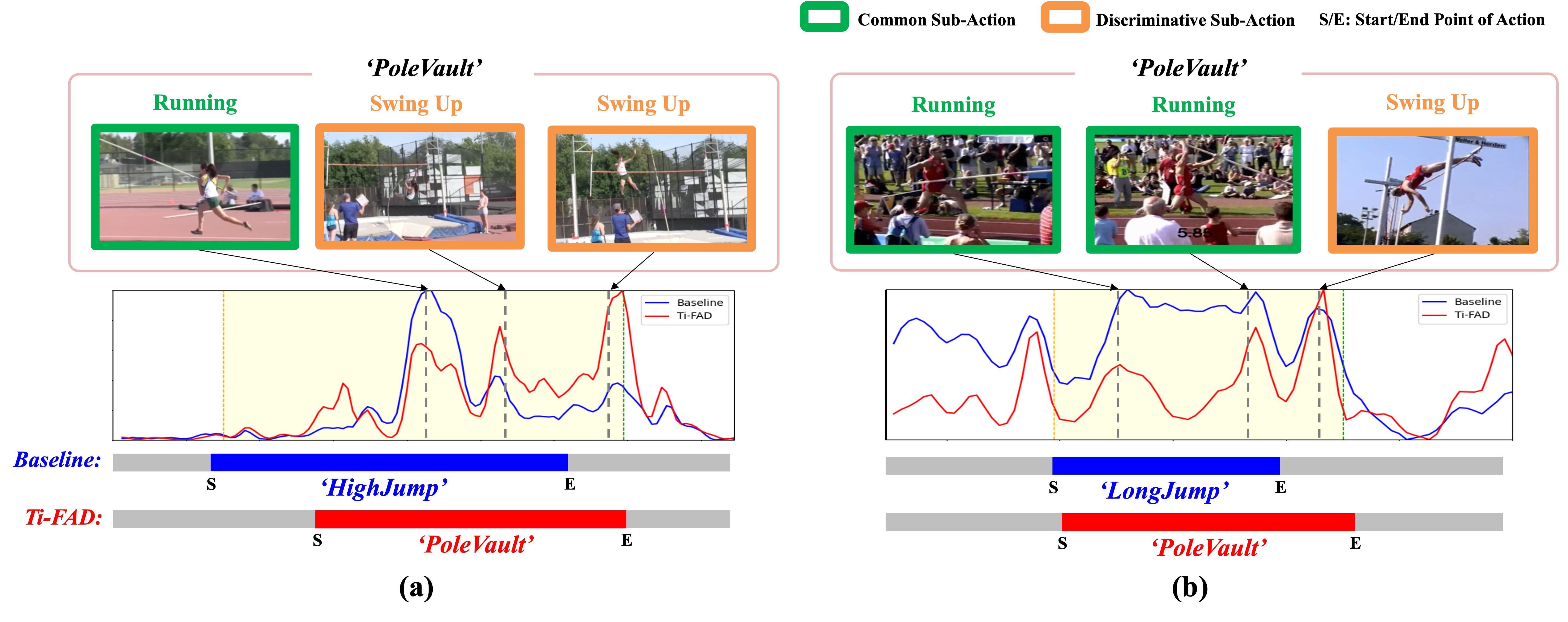}
            \vspace{-15pt}
            \caption{Visualization of the detection results on THUMOS14 in the 50\%-50\% setting.}
            \label{fig:vis}
            \vspace{-10pt}
        \end{figure}

        Fig.~\ref{fig:vis} shows visual examples of an unseen class \textit{PoleVault} with common sub-actions (e.g., \textit{Running}).
        In both Fig.~\ref{fig:vis}~((a)-(b)), our baseline (\textcolor{blue}{blue line}) over-focuses on the common sub-action (e.g., \textit{Running}), leading to incorrect detection:
        \textit{HighJump} in (a) and \textit{LongJump} in (b).
        In contrast, our Ti-FAD (\textcolor{red}{red line}) accurately detects the action based on the visual feature of the discriminative sub-action (e.g., \textit{Swing Up}). 
        By capturing the discriminative sub-action associated with the text information, Ti-FAD effectively identifies the unseen class.
        This ability to integrate text and visual features throughout the detection process significantly improves the model's performance in distinguishing between similar actions that share common sub-actions.
        
%%%%%%%%%%%%%%%%%%%%%%%
%    Conclusion    %
%%%%%%%%%%%%%%%%%%%%%%%
\section{Conclusion}
\label{sec:conclusion}
% In this paper, we propose Text-infused and Foreground-aware Action Detection (Ti-FAD), a novel method for ZSTAD that enhances the integration of text and visual information through Text-infused Cross Attention (TiCA) and foreground-aware head.
In this paper, we propose Text-infused and Foreground-aware Action Detection (Ti-FAD), a novel approach designed to address a common-action bias issue in ZSTAD by enhancing the integration of text and visual information. 
Ti-FAD achieves this through Text-infused Cross Attention (TiCA), which strengthens the model’s ability to capture text-related sub-actions and a foreground-aware head that differentiates action segments from the background, leading to an accurate detection process.
Our extensive experiments show that Ti-FAD effectively addresses a common-action bias issue and achieves superior performance compared to state-of-the-art ZSTAD methods on THUMOS14 and ActivityNet~v1.3.
Despite the significant improvements, Ti-FAD's scalability to larger datasets and real-time processing capabilities remains to be fully explored.  
Additionally, extending our approach to incorporate other modalities, such as audio or depth information, can be studied to enhance performance.

% \paragraph{Limitations.}
% Ti-FAD's scalability to larger datasets and its suitability for real-time processing remain areas for future exploration. Additionally, extending the approach to incorporate other modalities, such as audio or depth information, could enhance performance.
% Our DAAN introduces a foreground-aware alignment method to the research of zero-shot action detection. However, the classification ability for novel classes is still limited by pre-trained
% vision-language models. How to further narrow this limitation is our future research focus.

%%%%%%%%%%%%%%%%%%%%%%%
%    Acknowledgment    %
%%%%%%%%%%%%%%%%%%%%%%%
% \section*{Acknowledgment}
\vspace{7pt}
\footnotesize
\noindent \textbf{Acknowledgement.} This work was supported by Institute of Information \& communications Technology Planning \& Evaluation (IITP) grant funded by the Korea government(MSIT) 
(No. RS-2019-II190079, Artificial Intelligence Graduate School Program (Korea University), 
No. 2021-0-02068, Artificial Intelligence Innovation Hub, 
No. RS-2024-00457882, AI Research Hub Project, and 
No. RS-2024-00336673, AI Technology for Interactive Communication of Language Impaired Individuals).
\newpage

{
\small
\bibliographystyle{plain}
\bibliography{references}
}

\clearpage
\end{document}